\documentclass[11pt,a4paper]{article}

\usepackage{iftex}
\ifPDFTeX
  \usepackage[T1]{fontenc}
  \usepackage[utf8]{inputenc}
\fi

\usepackage[margin=2.5cm]{geometry}
\usepackage{times}
\usepackage{textcomp}
\usepackage{amsmath,amssymb}
\usepackage{graphicx}
\usepackage{float}
\usepackage{url}
\usepackage[hidelinks]{hyperref}

\title{\textbf{Identifying Points Of Interest In Isfahan through Spatio-Temporal Hotspot Pattern Mining}}
\author{Abbas Azari$^{1}$, Reza Goudarzi$^{2}$, Hamid R. Rabiee$^{1}$\\
{\small $^{1}$\textbf{Data Science and Machine Learning LAB, Sharif University of Technology, Tehran, Iran}}\\
{\small $^{2}$\textbf{Radio Planning and Optimization Department, NAK, Tehran, Iran}}\\
{\small \texttt{abbas.azari@researcher.sharif.edu}, \texttt{reza.goudarzimehr@gmail.com}, \texttt{rabiee@sharif.edu}}}
\date{}

\hypersetup{
  pdftitle={Identifying Points Of Interest In Isfahan through Spatio-Temporal Hotspot Pattern Mining},
  pdfauthor={Abbas Azari, Reza Goudarzi, Hamid R. Rabiee}
}

\begin{document}
\maketitle

\begin{abstract}
\noindent
This study presents a composite, multi-scale approach to urban point of interest identification through spatio-temporal hotspot pattern mining, based on a synthesis of hierarchical algorithm choice, spatio-temporal modeling, statistical hotspot identification, and topological data analysis (TDA) as a consistency check. Operating from anonymized cellular network usage for Isfahan over 19 consecutive days encompassing the 12-day Nowruz holiday, we begin by building a hybrid spatial weights matrix tuning sparsity and connectivity, then apply Global Moran's I, LISA, and Getis-Ord Gi$^{*}$ to pinpoint local clusters. We split activity into seventeen classes to distinguish where new areas of activity are appearing, where they are established and where they are disappearing. We introduce a TDA-based cross-check step, partitioning the study area into overlapping spatio-temporal cubes, computing stable homological features, and checking these topological clusters against the Gi$^{*}$ results; agreement between the two is reported descriptively. In the end, placing our ongoing hotspot maps over traditional census-based maps shows areas that were otherwise hidden from earlier, static analysis. These results are limited to one city, 19 consecutive days and one holiday window; within that scope, taking into account both space and time can inform those who plan the allocation of resources, infrastructure and key policies.
\vspace{6pt}

\noindent\textit{Keywords:} hotspot analysis, TDA, spatial statistics, pattern mining, urban analytics, points of interest, temporal patterns, mobile data analysis
\end{abstract}

\section{Introduction}\label{introduction}

Better geospatial computing tools have made it easier to spot important
areas of city activity using the latest data. Identifying points of
interest (POIs) in cities has mainly depended on static data such as
censuses, maps of how land is used and survey information. Although
these sources give us basic facts, they are not good at describing how
behavior changes over different times and locations.

The way people move and interact in cities is always changing according
to time which day it is and what cultural events are happening. Most
common POI analysis methods ignore these changes because they do not
look at how things change over time.

It creates a chance to analyze what happens in cities at a more detailed
and precise time and location. By studying the hotspots and coldspots in
interactions at different times, researchers learn more about how city
life is changing.

Mobile phone data allow visualizing the flow of people throughout the
entire urban system. They can be used to develop predictive models in a
city-scale as a low-cost estimation for traffic. These data sets can
help one perform urban management, route planning, traffic estimation,
emergency detection, and general traffic monitoring. Moreover, mobile
data can be regarded as operational information on cities'
administration by aggregating people traces and collecting mobile phone
traffic as a result of their behaviors {[}1{]}.

\section{Literature Review}\label{literature-review}

The application of spatial statistics to urban analysis has evolved
significantly over the past two decades. Anselin development of Local
Indicators of Spatial Association (LISA) made it possible to spot
clusters and outliers in geographic data {[}2{]}. Later, Getis and Ord
introduced the Gi* statistic which changed the way hot spots are
identified in geographical research {[}3{]}. A group of researchers at
Northeastern University looked at cell phone records to find that travel
patterns for people in European countries are highly predictable {[}4{]}.
Other studies have looked at human mobility in order to enhance
understanding of population distribution beyond static census data
{[}5{]}, {[}6{]}.

Some urban studies have used this approach. Kang et al.~tracked mobile
phone activity to find busy areas in Seoul which supported the idea that
these hotspots closely followed the city's layout and transportation
network {[}7{]}. Ratti analyzed cellular network records in different
cities in Europe to expose the daily activity in different parts of the
city {[}8{]}.

In the context of Middle Eastern cities, Alawadi and Benkraouda applied
spatial statistics to activity data in Dubai, revealing how the city\textquotesingle s
unique urban form influences movement patterns {[}9{]}. However, limited
studies about cities in Iran have been done by looking at them in this
way, particularly during times when Nowruz is being celebrated.

Using these key points, a number of recent investigations have improved
hotspot detection approaches. Jain and Bhat

\begin{figure}[H]
\centering
\includegraphics[keepaspectratio,width=5.98in]{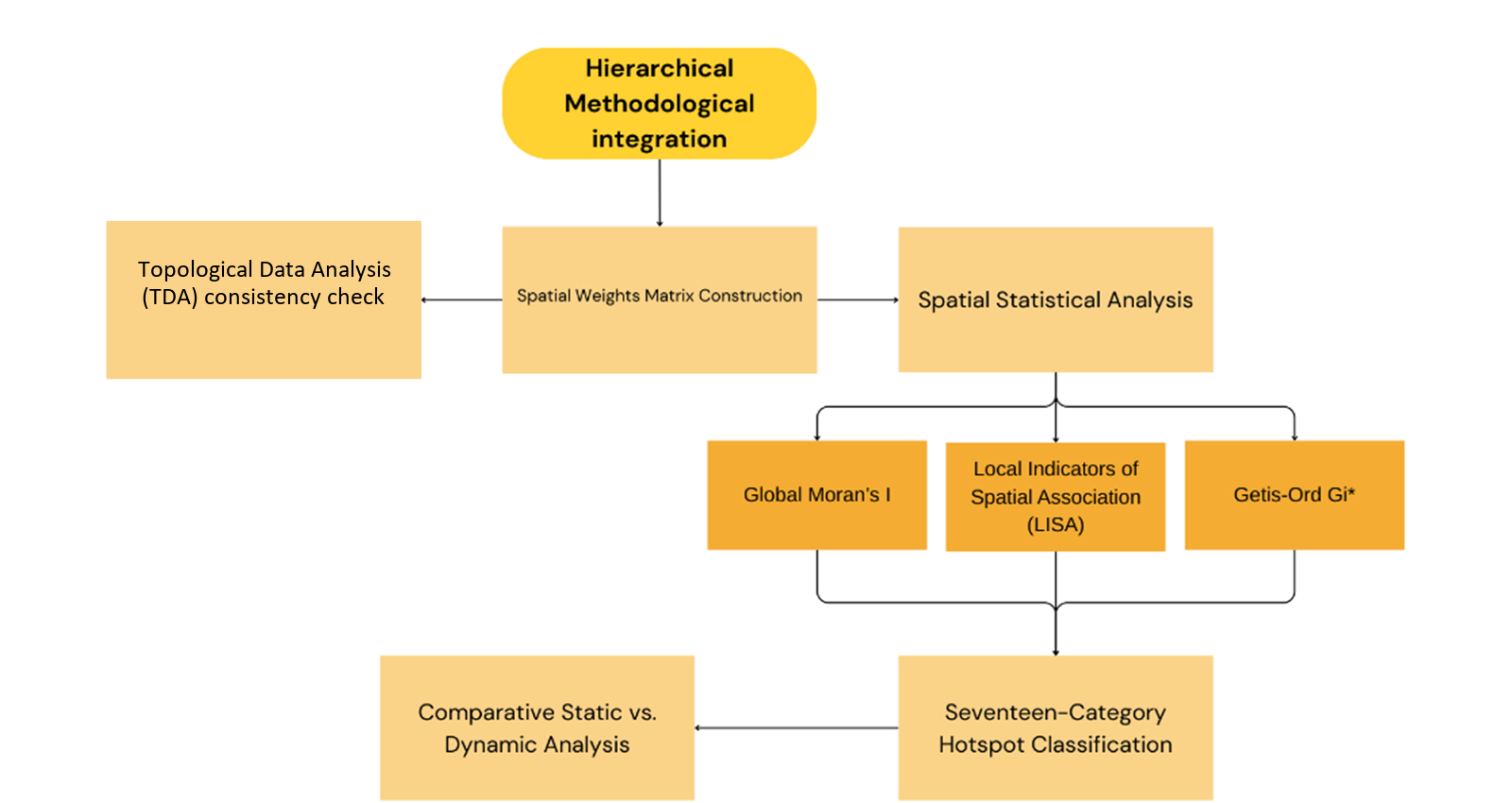}
\caption{Workflow of hotspot detection methods}
\label{fig:1}
\end{figure}

presented a comprehensive model encompassing eight spatiotemporal
hotspot detection algorithms, ranging from space--time scan statistics
to bio-inspired optimization methods, and also outlined standard
evaluation strategies {[}10{]}.Butt et al.~published the initial
systematic review for spatio-temporal hotspot detection and forecasting,
synthesizing results from across 49 studies to compare clustering,
time-series analysis, and deep learning methods\textquotesingle{} contribution, besides
detailing key challenges and future directions {[}11{]}. Recently Lately,
Cao and Sun applied a spatiotemporal graph convolutional network (STGCN)
to data from New York City taxis, revealing how state-of-the-art deep
learning methods can improve accuracy over usual rivals in forecasting
urban hotspots {[}12{]}. Together, these studies show a shift from
traditional statistical methodologies to data-driven and
machine-learning methods in urban analytics, placing significant context
onto the 17-category taxonomy and its ability to uncover richness with
which cities change. The spatio-temporal cube approach, originally
developed within Esri's ArcGIS framework {[}13{]}, has gained traction as
a methodological framework for analyzing urban dynamics. This method
involves aggregating spatial data over time into a three-dimensional
cube, where each cell (or ``bin'') represents a location at a specific
time interval. Harris et al. demonstrated how this framework could
expose temporal trends that remain hidden in static analyses {[}14{]}.
The same ArcGIS/space--time-cube lineage also includes a 17-category
classification system for spatio-temporal activity patterns {[}13{]},
{[}14{]}, expanding beyond simple binary hotspot/coldspot designations to
capture the nuanced dynamics of urban activity.

\section{Innovation and Contribution}\label{innovation-and-contribution}

Our contribution is best described as a combination of adopted methods
and new work. From the existing literature we adopt Global Moran's I,
LISA and Getis-Ord Gi$^{*}$ {[}2{]}, {[}3{]}; the space--time cube
{[}13{]}, {[}14{]}; Vietoris--Rips complexes and persistence diagrams
{[}15{]}, {[}16{]}; and the eight-class algorithm structure laid out by
Jain and Bhat {[}10{]}, which we apply to Isfahan cellular data. That
structure helps to establish a concrete framework to illustrate how one
can choose and contrast algorithms for the specific urban forms in an
area.

Two elements of the work are new. First, we construct a hybrid
spatio-temporal weights matrix: from the 28 potential neighbours
(spatial $\times$ temporal), the six most relevant are selected based on
a similarity metric. For efficiency, this weighted graph is built by
optimizing the choice in sparsity and pruning links selectively; for
reliability, it offers the compromise among the computational effort
involved and the number of useful features preserved. Second, we use a
Topological Data Analysis (TDA) layer as a consistency check against
the Gi$^{*}$ hotspot set. We divide the study region in space and time
into six overlapping cubes, identify five persistent clusters in each
cube, and check the agreement between these clusters and the
Gi$^{*}$ clusters; that agreement is reported descriptively.

We take cues from recent applications of TDA in urban studies. Huang and
Wu, for instance, proved that TDA based on persistence homology is able
to recover activity-travel patterns and how individuals traverse space
and time without dimension reduction {[}15{]}. Feng et al.~have similarly
applied TDA to examine street networks and other spatial networks to
reveal topological properties that can be useful to urban studies
{[}16{]}.

The seventeen-category labeling scheme captures transitions among daily
routines, day peak hours, end-of-day rituals, and cultural celebrations
including Nowruz. It is an application of the existing classification
from the ArcGIS/space--time-cube lineage {[}13{]}, {[}14{]}, not a new
contribution of this paper; its role is descriptive, characterizing how
hotspot and coldspot status changes over time.

Finally, by comparing our activity-based dynamic hotspot maps to
standard census-based density maps, we exhibit considerable disparities.
Our findings emphasize the limitation of using static population
statistics in urban planning and the practical relevance of our
technique in capturing the urban activity timing patterns.

\section{Study Area and Context}\label{study-area-and-context}

\subsection{Isfahan: Historical and Urban Context}\label{isfahan-historical-and-urban-context}

Located centrally in the country, Isfahan is the third-most-populated
city in Iran, having an approximate population of 2 million people
{[}17{]}. More than 2,500 years old, previously being the capital of
Persia under the rule of the Safavid empire from 1598 to 1722 {[}18{]},
Isfahan is famous for their cultural and architectural heritage. Famous
for their distinctive Islamic buildings, vibrant souks, and bridges over
the Zayandeh Rud River.

In the city center lies Naqsh-e Jahan Square, one of the sites
designated as a UNESCO World Heritage Site, which is edged by monuments
from the Safavid period such as Shah Mosque, Ali Qapu Palace, and Grand
Bazaar {[}19{]}. While there is both the narrow, traditional paths and the
wide, new avenues in the organization of the city, there is the
integration of traditional and contemporary town planning.

\subsection{Nowruz Cultural Significance}\label{nowruz-cultural-significance}

Overlap for the first 12 days includes Nowruz which is an important time
in Iranian culture. The daily routines of work are affected and families
gather for celebrations, people spend more money and visit their loved
ones.

The activity in cities during the holiday season is not the same as
weekday days. More people come to Attractions, shops in commercial
districts are busier and usual local activities shift, whether residents
remain in their homes or move elsewhere. Finding these patterns tells us
how the city works during events, allowing for better preparation and
service planning

\section{Methodology}\label{methodology}

\subsection{Data Source and Preprocessing}\label{data-source-and-preprocessing}

It depends on anonymized cell network activity for 19 straight days
throughout the 12-day Iranian New Year holiday.

People share their activity patterns, but their identities are not
linked to the data. The data was gathered at regular intervals and
aggregated in hexagonal cells over the Isfahan metropolitan region.

To measure the cumulative count of inter-connected users, we employed a
multi-faceted algorithmic approach, as shown in Figure 2, which
summarizes the schematic description of the process. The following
section briefly describes the steps:

\begin{figure}[H]
\centering
\includegraphics[keepaspectratio,width=3.42in]{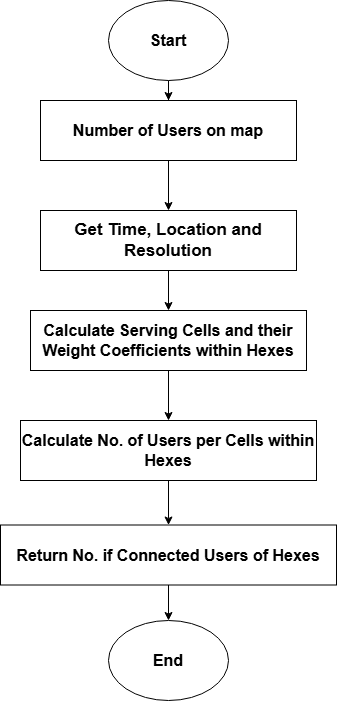}
\caption{User estimation algorithm}
\label{fig:2}
\end{figure}
Hexagonal Spatial Indexing: Hexagonal grid
structure was used to tile the region of interest, i.e., the H3 spatial
index proposed by Uber. This kind of structure offers even coverage and
high spatial analysis capability {[}20{]}.

Okumura--Hata Path-Loss Model: Signal frequency, terrain, and
antenna-related signal attenuation were simulated using the empirical
Okumura--Hata formula, which is highly used for urban environments
{[}21{]}.

Gradient Descent Optimization: Gradient descent optimization was used to
optimize model parameters by reducing the mean square error between
signal strengths estimated and signal strengths measured {[}22{]}.

Top-K Serving Cell Selection: Top K serving cells for each hexagon were
chosen based on the calculated path-loss, utilizing the maximum signal
coverage values for the received power {[}23{]}.

Probabilistic user allocation: Users were probabilistically allocated to
cells using timing-advance range bins and signal-strength weighting to
create an accurate user distribution heatmap {[}24{]}.

\subsection{Spatial Weights Matrix Construction}\label{spatial-weights-matrix-construction}

A critical methodological challenge in spatial statistics is defining
the neighborhood structure through an appropriate spatial weight matrix.
Three approaches were considered and evaluated:

\subsubsection{Queen Contiguity Method}\label{queen-contiguity-method}

The initial approach utilized a Queen contiguity weights matrix, which
defines neighboring polygons as those sharing at least one vertex {[}2{]}.
This process involved:

\textbullet{} Creating bounding boxes for each polygon

\textbullet{} Filtering candidate pairs to those with overlapping bounding boxes

\textbullet{} Testing whether polygons share any common point

\textbullet{} Constructing a binary adjacency matrix

\textbullet{} Computing the weights matrix by normalizing the adjacency matrix rows

\subsubsection{K-Nearest Neighbors (KNN) Method}\label{k-nearest-neighbors-knn-method}

The second approach employed a K-Nearest Neighbors spatial weights
matrix with k=6 neighbors, selected based on Euclidean distance between
cell centroids {[}11{]}, {[}7{]}:

\textbullet{} Calculating the center point of each hexagonal cell

\textbullet{} Computing Euclidean distances between all cell pairs

\textbullet{} For each cell, selecting the 6 closest neighbors

\textbullet{} Applying row standardization to ensure each row sums to 1

\subsubsection{Spatio-Temporal Hybrid Method}\label{spatio-temporal-hybrid-method}

The approach finally took both space and time into account by seeing
neighbors as those in the same place and the previous or next time
interval. Today, similar strategies are used in urban mobility and
hotspot detection to enhance accuracy when things are always changing
{[}12{]}, {[}10{]}:

\textbullet{} For each hexagonal region, identifying six spatially contiguous
neighbors

\begin{figure}[H]
\centering
\includegraphics[keepaspectratio,width=3.23in]{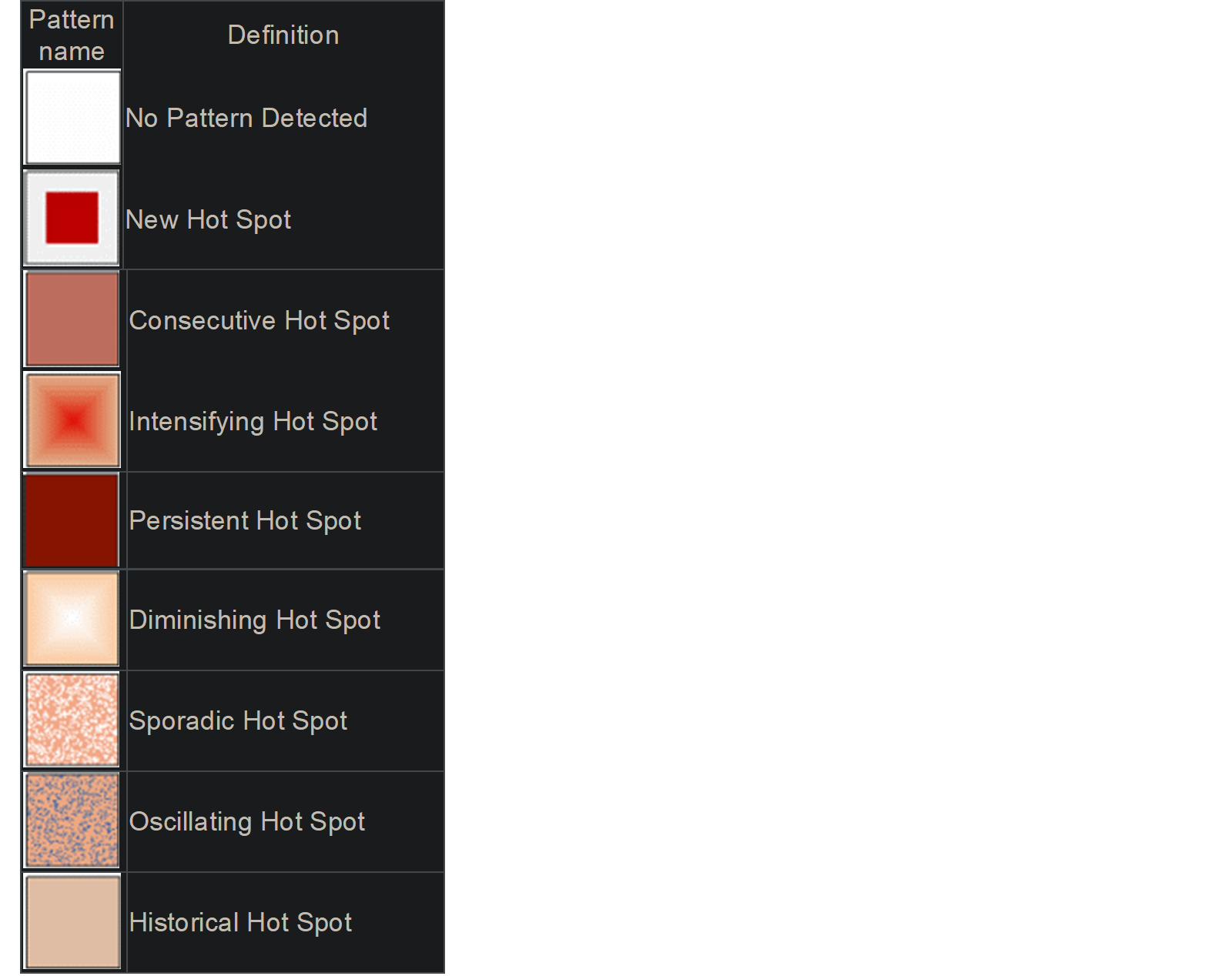}
\caption{Hotspots and coldspots}
\label{fig:3}
\end{figure}

\begin{figure}[H]
\centering
\includegraphics[keepaspectratio,width=0.47\linewidth]{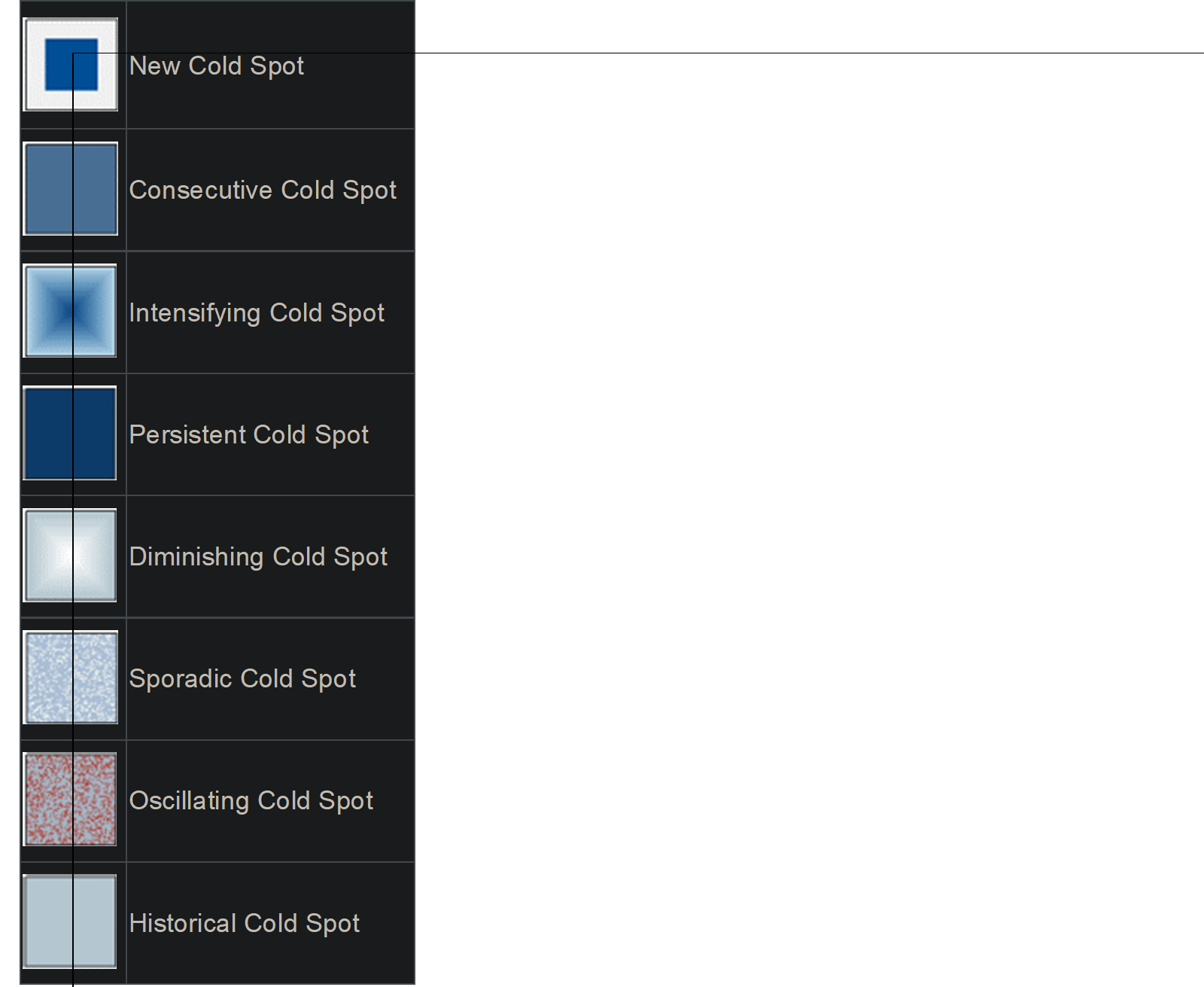}\hfill
\includegraphics[keepaspectratio,width=0.47\linewidth]{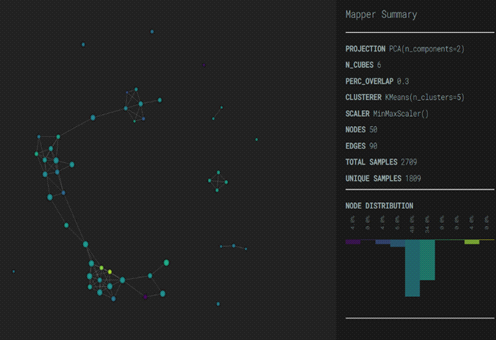}
\caption{TDA visualization with 6 cubes and 5 clusters}
\label{fig:4}
\end{figure}
\textbullet{} Incorporating temporal adjacency by
including the cell\textquotesingle s state and its neighbors\textquotesingle{} states from previous
time periods

\textbullet{} Implementing a hybrid approach that combines KNN (six spatial
neighbors) with data from the previous three hours

\textbullet{} From the resulting 28 potential neighbors (spatial $\times$ temporal),
selecting the six most relevant based on a similarity metric

This spatio-temporal approach balances computational feasibility with
the conceptual requirement to capture both spatial and temporal
dependency structures, making it suitable for identifying activity
hotspots that persist across both dimensions {[}14{]}.

\subsection{Spatial Autocorrelation Analysis}\label{spatial-autocorrelation-analysis}

\subsubsection{Global Moran\textquotesingle s I}\label{global-morans-i}

Global Moran\textquotesingle s I was calculated to assess overall spatial
autocorrelation {[}2{]}:

\(I_{i} = \frac{x_{i} - \overline{x}}{m_{2}}\sum_{j = 1}^{N}{w_{ij}\left( x_{j} - \overline{x} \right)}{,m}_{2} = \frac{\sum_{i = 1}^{N}\left( x_{i} - \overline{x} \right)^{2}}{N}\)
\emph{(1)}

Where:

\begin{itemize}
\item
  \(x_{i}\) represents the value at location \(i\)
\item
  \(\overline{x}\) is the global mean
\item
  \(w_{ij}\) is the spatial weight between locations \(i\) and \(j\)
\item
  \(N\) is the number of locations
\item
  \(W\) is the sum of all weights
\end{itemize}

This statistic provided a "sanity check" to confirm the presence of
spatial patterning in the data before proceeding with more detailed
local analyses

\subsubsection{Local Moran\textquotesingle s I (LISA)}\label{local-morans-i-lisa}

Local Indicators of Spatial Association were calculated to identify
spatial outliers {[}2{]}:

\(I_{i} = \frac{x_{i} - \overline{x}}{m_{2}}\sum_{j = 1}^{N}{w_{ij}\left( x_{j} - \overline{x} \right)},m_{2} = \frac{\sum_{i = 1}^{N}\left( x_{i} - \overline{x} \right)^{2}}{N}\)
(2)

This statistic identifies areas where values differ significantly from
their neighbors, including high-value areas surrounded by low values
("high-low") and low-value areas surrounded by high values
("low-high").

\subsubsection{Getis-Ord Gi* Statistic}\label{getis-ord-gi-statistic}

The Getis-Ord Gi* statistic was employed to identify statistically
significant hotspots and coldspots {[}3{]}:

\(G_{i}^{*}\  = \ \frac{\sum_{j}^{}{w_{ij}x_{j}} - \ \overline{X}\sum_{j}^{}w_{ij}}{S\sqrt{\frac{n\sum_{j}^{}{w_{ij}}^{2} - {(\sum_{j}^{}w_{ij})}^{2}}{n - 1}}}\)
(3)

Where:

\begin{itemize}
\item
  \(\overline{X} = \frac{1}{n}\sum_{k}^{}x_{k}\)
\item
  \(S = \sqrt{\frac{1}{n}\sum_{k}^{}x_{k}^{2} - {\overline{X}}^{2}}\)
\end{itemize}

The Gi* statistic produces z-scores, with high positive values
indicating hotspots and high negative values indicating coldspots. A
significance threshold of p = 0.05 (\textbar Z\textbar{} $\geq$ 1.96) was applied to
identify statistically significantclusters.

\subsection{Spatio-Temporal Classification}\label{spatio-temporal-classification}

To capture the dynamic nature of activity patterns, a 17-category
classification system was developed based on how hotspot/coldspot status
changes over time:

\textbullet{} 8 Hotspot Types: e.g., persistent, emerging, diminishing, oscillating

\textbullet{} 8 Coldspot Types: e.g., sporadic, historical, consecutiv

\textbullet{} 1 Null Category: no significant clustering

This classification system enables detailed characterization of activity
patterns, revealing not just where hotspots and coldspots occur, but how
they evolve throughout the day and across different days {[}10{]}, {[}13{]}.

\subsection{TDA-Based Consistency Check}\label{tda-based-consistency-check}

In the context of this study, we use the term cube to denote the
three-dimensional time-space unit partitioning the dataset space-wise
and time-wise with the aim of subjecting it to the application of the
TDA. Each cube has three dimensions: latitude, longitude, and time,
partitioning the study area virtually into overlapping volume segments.

Topological Data Analysis (TDA) is used here to cross-check the hotspots
detected using statistical methods, adding a second view of the same
data. Rather than relying solely on spatial-statistical metrics such
as the Getis-Ord Gi* statistic (Eq. (3)), which rely on spatial weight
matrices and generate z-scores to detect clustering, TDA looks at the
\textquotesingle arrangement\textquotesingle{} of activation at different spatial and temporal scales,
allowing the identification of features across a range of distance
thresholds. By using topological approaches and connecting them to our
Gi* clusters, we check the agreement between the two descriptions of the
same activity data rather than relying on the model construction alone
{[}15{]}.

TDA consistency-check process:

The TDA cross-check begins with the spatio-temporal division of research
space and time into overlapping 3D cubes by latitude, longitude, and
time. Simplicial complexes are built from the cubes according to
hex-level intensity values to create a point cloud, from which a Rips
complex is built at different distance thresholds ($\varepsilon$). This topological
change enables one to calculate a persistence diagram, a plot of birth
and death (b, d) pairs for the creation and destruction of topological
features like loops (H$_{1}$) and connected components (H$_{0}$), with more
persistent features having greater (d--b) differences. Stable H$_{0}$ traits
are termed the "topological clusters," spatial signatures of which are
separated and compared with Gi* clusters in each time period using the
Jaccard index or bottleneck distance for overlap calculation. Consistency
is checked by testing whether spatial scales are preserved across cubes
with the same topological properties; where differences are found,
statistical properties are more strongly interrogated {[}16{]}. This
multi-scale TDA method provides a descriptive check on whether the
detected hotspots are consistent with the topological structure of the
user activity data.

\subsection{Comparative Static vs.~Dynamic Analysis}\label{comparative-static-vs.-dynamic-analysis}

In order to estimate value added by te mporal information, we conduct
comparative analysis by overlying dynamically generated hotspot maps
derived from real-time mobile phone usage on static population density
maps based on the census {[}1{]}.

\textbullet{} High-density residential zones with little activity.

\textbullet{} Commercial and cultural hubs, by contrast, frequently emerged as
hotspots in dynamic analysis, yet remain invisible in static datasets.

These findings point out the basic limitation of traditional static
population-only city-level analysis. With the introduction of
spatiotemporal dynamics, near-real-time network information discloses
functional urban patterns---composed by commuter, tourist, and
recreational activity---critical to infrastructure planning, service
delivery, and catastrophe response. This gives substance to the notion
that spatiotemporal models provide more realistic and actionable
information about urban dynamics than static demographic statistics.

During the weekends, urban usage patterns differ significantly from
static resident population distributions. High-density resident areas,
typically mapped through census-derived static maps, are actually
no-pattern areas when observed through dynamic network usage layers.
Low-density areas become dynamic hot spots, powered by, say, tourism,
religious practice, commercial traffic, and leisure pedestrian movement.

\begin{figure}[H]
\centering
\includegraphics[keepaspectratio,width=3.38in]{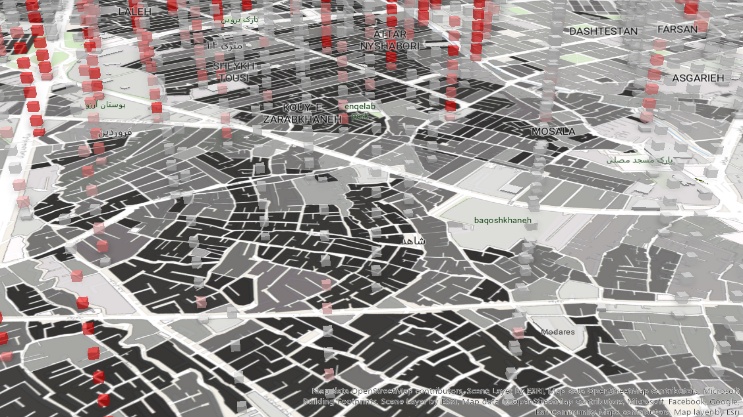}
\caption{Detected hotspot in high-population-density residential area}
\label{fig:5}
\end{figure}

\begin{figure}[H]
\centering
\includegraphics[keepaspectratio,width=3.38in]{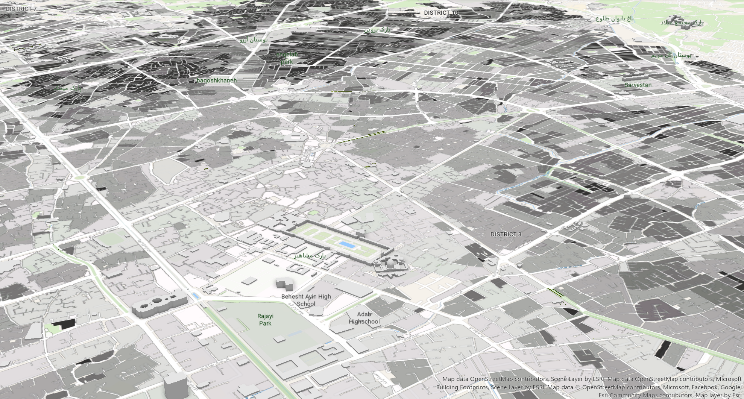}
\caption{Population density in Naqsh-e Jahan Square}
\label{fig:6}
\end{figure}

\begin{figure}[H]
\centering
\includegraphics[keepaspectratio,width=3.38in]{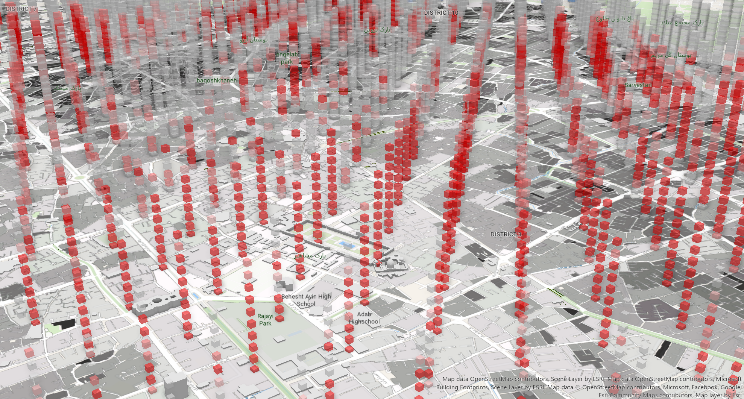}
\caption{Detected hotspot clustering around Naqsh-e Jahan Square}
\label{fig:7}
\end{figure}
This imbalance is seen from Figures 5 to
7. In the case of Figure 5, high-density residential has low intensity
of activity, where the majority of the cells are statistically
non-significant. Figure 7, however, indicates the Naqsh-e Jahan
Square---a prestigious cultural and historical place---that is marked as
a hotspot consistently, despite being inside the overall lower-density
area. These patterns indicate static

\begin{figure}[H]
\centering
\includegraphics[keepaspectratio,width=2.14in]{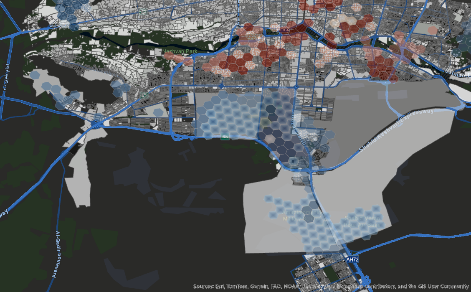}
\caption{TDA comparison with hotspots on map}
\label{fig:8}
\end{figure}

\begin{figure}[H]
\centering
\includegraphics[keepaspectratio,width=2.14in]{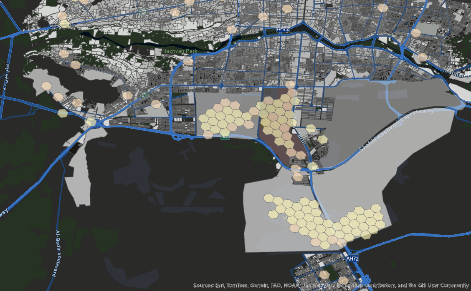}
\caption{Static map of Isfahan}
\label{fig:9}
\end{figure}

\begin{figure}[H]
\centering
\includegraphics[keepaspectratio,width=2.12in]{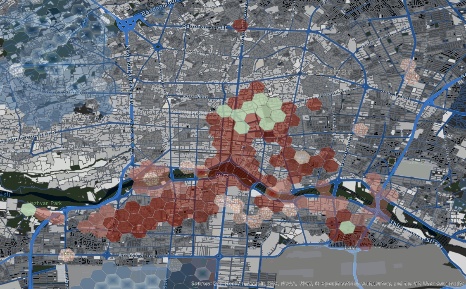}
\caption{TDA-identified Cluster 1 from Cube 5, shown in green}
\label{fig:10}
\end{figure}

\begin{figure}[H]
\centering
\includegraphics[keepaspectratio,width=2.12in]{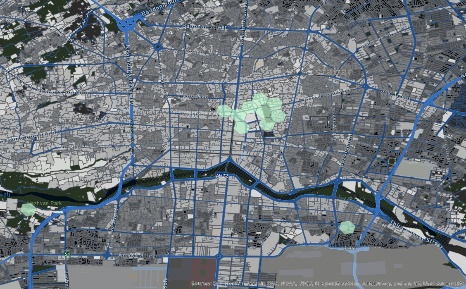}
\caption{Overlay of Gi$^{*}$ statistically significant hotspots (red) on top of TDA Cluster 1 from Figure 10}
\label{fig:11}
\end{figure}

\begin{figure}[H]
\centering
\includegraphics[keepaspectratio,width=3.42in]{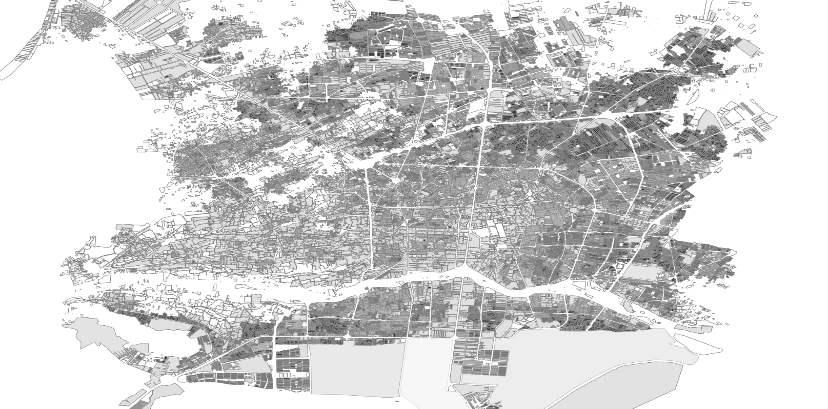}
\caption{TDA-identified Cluster 0 from Cube 1, visualized using yellow hexagonal cells}
\label{fig:12}
\end{figure}

\begin{figure}[H]
\centering
\includegraphics[keepaspectratio,width=3.75in]{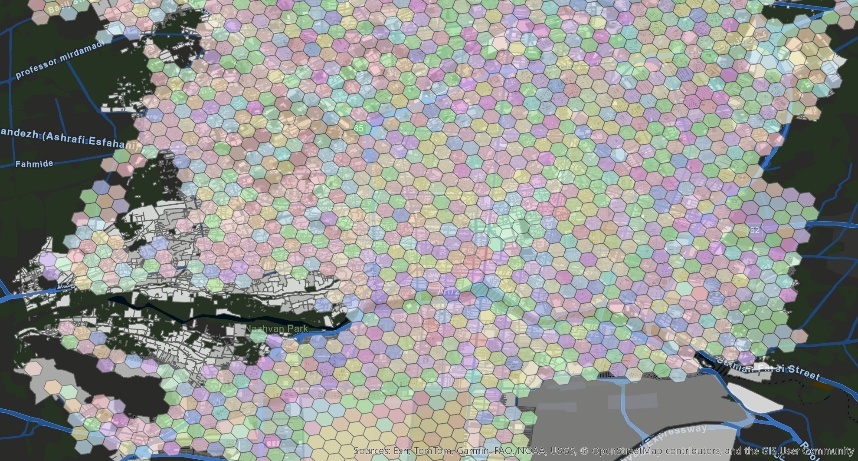}
\caption{Overlay of Gi$^{*}$ coldspots (blue) on TDA Cluster 0 from Figure 12}
\label{fig:13}
\end{figure}
population maps\textquotesingle{} incapability to express
actual functional utilization of urban space on non-working days.

Conversely, weekday nights exhibit geographical patterning of activity
nearer to population density. As people commute back to their homes from
their workplaces and reduce leisure time, hotspot clusters move to the
resident areas, indicating an increase in dynamic activity and static
population density. The need to incorporate time-variable models to
study the utilization of urban space and movement is also emphasized
through this time variation.

\section{Results and Discussion}\label{results-and-discussion}

\subsection{TDA and Hotspots comparison}\label{tda-and-hotspots-comparison}

On a close examination of our Gi* hotspot results compared to the
clusters identified by the TDA approach (as shown in Figure 8), we
noticed an extremely good agreement: out of the 6 cubes (30 \% overlap),
the TDA algorithm identified 30 persistent clusters which, when compared
with one another, resulted in 90 matching cluster pairs. This
considerable overlap illustrates that the characteristics highlighted
using persistent homology are in close alignment with the ones
highlighted using classical spatial statistics, allowing a
cross-methodological consistency check of the main activity hubs. The
reported overlap is a descriptive count of agreement between two methods
run on the same dataset, not an inferential validation, and a
precision/recall evaluation would require independent ground truth that
this study does not have.

By serially overlaying every TDA-derived cluster onto its corresponding
Gi* analogue on the one hand---and vice versa on the other hand---we
could check our hotspot detection pipeline against a second,
topology-based approach. Since these two approaches agree closely, the
agreement is consistent with our findings reflecting actual urban
hotspots rather than random noise. It suggests that the mix of
statistics and topology yields mutually consistent results.

Figures 10 through 13 show select examples illustrating the efficiency
of the TDA-based consistency check and its agreement with statistically
computed hotspot detection. These images illustrate structural
congruence between topological clusters and Gi* statistical hotspots.

The green hexagonal cells in Figure 10 constitute Cluster 1 of Cube 5,
identified solely through the TDA algorithm independently of
neighborhood or adjacency relation. The clusters are calculated through
the topological analysis of persistent homological features of the
activity. When the statistically calculated Gi* hotspot layer is
overlaid upon this cluster in Figure 11, the TDA result shows an almost
perfect spatial congruence with statistically significant hotspots. The
cluster significantly overlaps the iconic city landmark Naqsh-e Jahan
Square, an important cultural and commercial point of interest, further
indicating the consistency of the topological clustering.

\begin{figure}[H]
\centering
\includegraphics[keepaspectratio,width=0.32\linewidth]{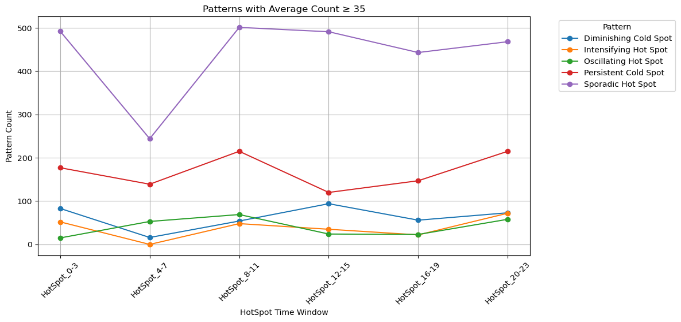}\hfill
\includegraphics[keepaspectratio,width=0.32\linewidth]{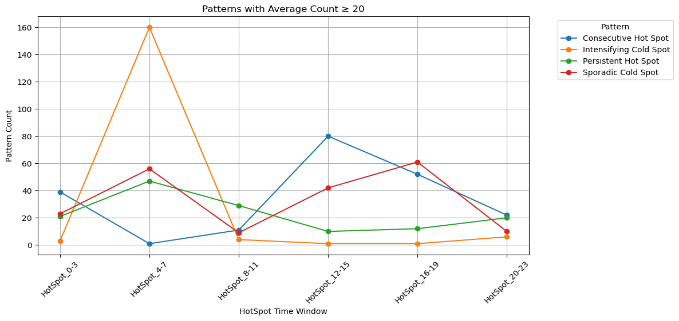}\hfill
\includegraphics[keepaspectratio,width=0.32\linewidth]{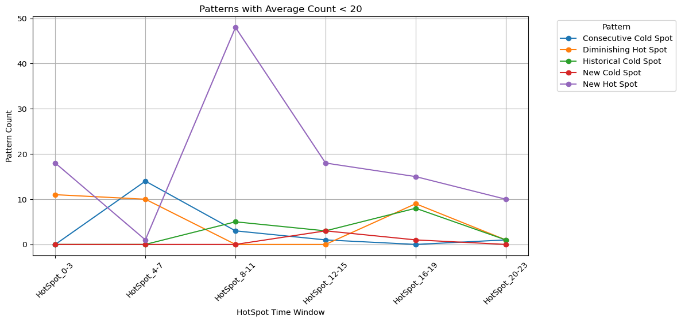}
\caption{Weekday hotspots' frequency aggregate by time}
\label{fig:14}
\end{figure}

\begin{figure}[H]
\centering
\includegraphics[keepaspectratio,width=0.32\linewidth]{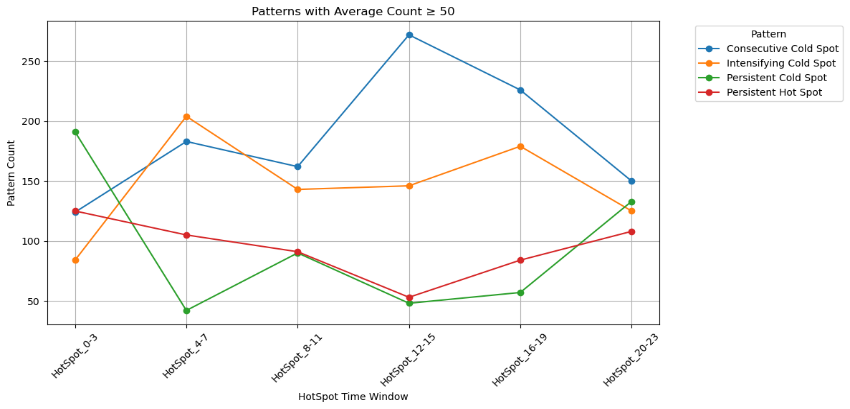}\hfill
\includegraphics[keepaspectratio,width=0.32\linewidth]{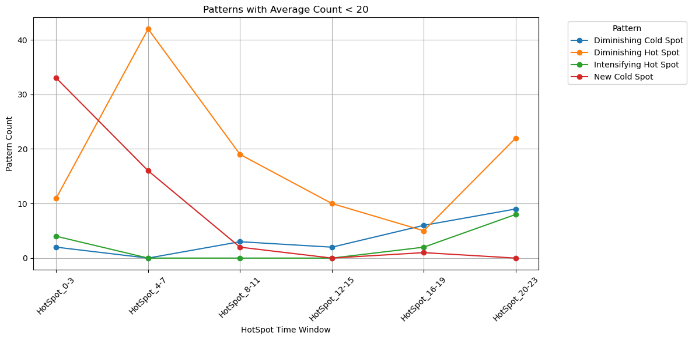}\hfill
\includegraphics[keepaspectratio,width=0.32\linewidth]{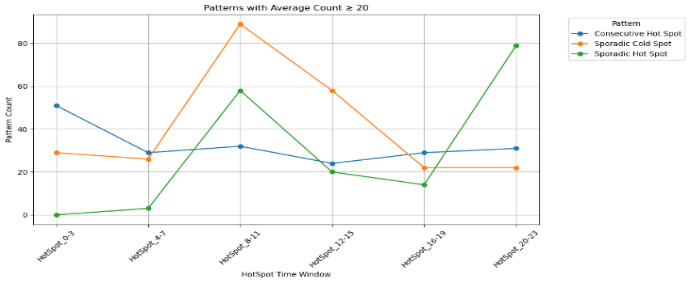}
\caption{Holiday hotspots' frequency aggregate by time}
\label{fig:15}
\end{figure}
A further instance is presented in Figures
12 and 13, where the bright yellow hexagon cells represent Cluster 0 of
Cube 1, which has been retrieved through the application of TDA.
Overlaid on the Gi* coldspot map, such TDA-determined regions perfectly
match those that are statistically defined as being coldspots. This
helps support the assertion that the application of topological
techniques is not only useful in uncovering hubs of activity, but in
identifying low-activity or sparsely active urban areas.

These examples show the advantage of using TDA to detect hotspot
locations in space-time. As shown also in Figure 8, all TDA-labeled
clusters across the dataset have persistent spatial coincidence with
statistical hotspot and coldspot behavior. The comparison suggests
that the TDA clusters are not hypothetical topological shapes but
instead mark genuine, interpretable urban patterns around space-time
persistence.

\subsection{Static Analyses of Population Distribution}\label{static-analyses-of-population-distribution}

By looking carefully at (Figures 14--15), we discover what influences
occur in hotspot and coldspot patterns at different times of the year.
According to our studies, hotspots and coldspots behave similarly: no
more hotspots are discovered on the last day of holidays and the rate of
coldspots lowers almost to zero except during the afternoon break (from
12 to 15 PM). Compared to weekends, workdays show a sharp rise in new
hotspot cases between 8--11 AM, reflecting many people leaving their
homes for public spaces then. Standard activities tend to keep hotspots
stable through workdays, but these areas come together in big groups
during main sleep times at the holidays, proving how habits shift when
regular duties finish. At holidays, you'll see that places often have
their highest coldspots which means those locations do not attract much
activity, despite being used at the same time as other places. Hotspots
on weekdays are spread out and

\begin{figure}[H]
\centering
\includegraphics[keepaspectratio,width=5.98in]{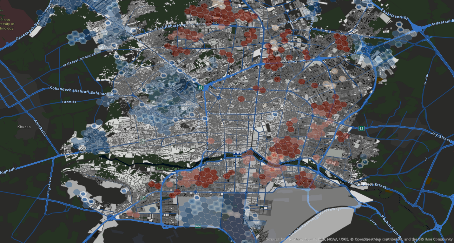}
\caption{Holiday hotspots result at 00--03}
\label{fig:16}
\end{figure}

\begin{figure}[H]
\centering
\includegraphics[keepaspectratio,width=5.98in]{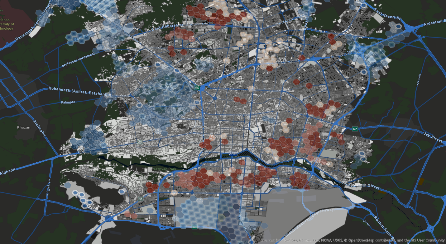}
\caption{Holiday hotspots result at 04--07}
\label{fig:17}
\end{figure}

\begin{figure}[H]
\centering
\includegraphics[keepaspectratio,width=5.98in]{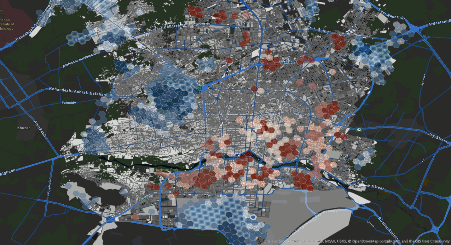}
\caption{Holiday hotspots result at 08--11}
\label{fig:18}
\end{figure}

\begin{figure}[H]
\centering
\includegraphics[keepaspectratio,width=5.98in]{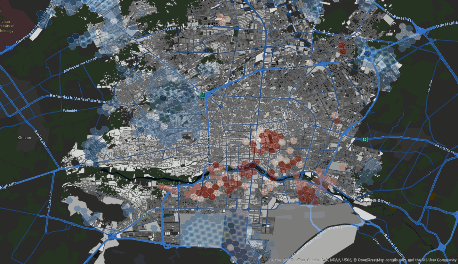}
\caption{Holiday hotspots result at 12--15}
\label{fig:19}
\end{figure}

\begin{figure}[H]
\centering
\includegraphics[keepaspectratio,width=5.98in]{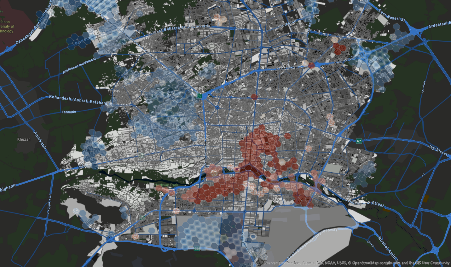}
\caption{Holiday hotspots result at 16--19}
\label{fig:20}
\end{figure}

\begin{figure}[H]
\centering
\includegraphics[keepaspectratio,width=5.98in]{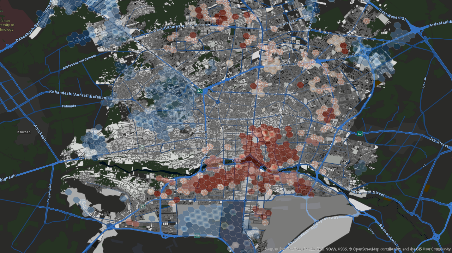}
\caption{Holiday hotspots result at 20--23}
\label{fig:21}
\end{figure}
indicate a more unsure and changing way
people use the city. According to the spatial data, when Nowruz
celebrations are going on at midday, there are few hotspots and more
transitional clusters, warning of decreasing activity. At night, the
celebrations are mainly in the city's center, with residents from
apartments outside usually inactive.

These are the main observations drawn from it:

Holiday periods show up as regular clumps on a graph, but workdays show
up briefly and are more scattered.

Rush-hour traffic during the week can be found in the same areas where
people are traveling to and from work, whereas night-time traffic is
predominantly around tourist destinations which happens every night.

Core urban districts like entertainment and central regions remain
steady neighborhoods throughout every era which underlines their key
place in a city.

Coldspot Dynamics: Recurring holiday coldspots reflect low-demand areas
of residence, whereas workday coldspots shift to reflect the trip flow
and lull.

Therefore, we see that the density shown in static census-population
maps fails to include the way urban growth and population can vary with
time.

life. We have found the truth about how humans move and stay together by
merging statistical hotspot identification, Topological Data Analysis
and clustering those changes over time. Combining a study of time and
space, our method uncovers much more detailed information about the
continuous growth and changes in the city.

\subsection{Spatial Distribution of Points of Interest}\label{spatial-distribution-of-points-of-interest}

Consistent hotspot patterns across multiple time periods (Figures
16-21), reveal several categories of points of interest within Isfahan:

1) Historical and Cultural Districts

The area surrounding Naqsh-e Jahan Square and the Grand Bazaar
consistently appears as a hotspot, particularly during daytime and
evening hours. This reflects the area\textquotesingle s importance as both a tourist
destination and commercial center. The intensity of these hotspots
increases during the Nowruz holiday period, indicating heightened
tourist activity.

2) Commercial Corridors

Major business avenues, especially Chahar Bagh Boulevard and Sepah
Street, possess consistent hotspot activity with growing density in the
evening times (16:00-19:59). These streets link different clusters of
hotspots, indicating their function as activity spines connecting
various urban centers.

3) Transportation Hubs

Proximities to main transportation hubs, such as the central bus station
and key transit stops, are found to be persistent hotspots at varying
time intervals. These findings point to the prominent influence of
transportation infrastructure on urban activity.

4) Entertainment Districts

Some of the southern suburbs in the city exhibit intense evening and
night hotspots (16:00-23:59) but less intense morning activity. This is
a typical temporal pattern for recreation districts with restaurants,
cafes, and entertainment centers.

5) Residential Clusters

Certain residential neighborhoods, especially in the eastern parts of
the city, exhibit moderate hotspot activity during morning and evening
but decreasing intensity at mid-day. This pattern is most probably
characteristic of high-density residential areas with vibrant street
life.

The activity-based approach employed in this study provides a more
nuanced understanding of how urban spaces function, revealing patterns
that demographic data alone cannot detect. For instance, areas that show

population density but low activity might represent residential zones
where people are registered as residents but spend minimal waking hours.
Conversely, areas with moderate population density but intense hotspot
patterns likely represent commercial or cultural districts that attract
visitors from across the city.

\subsection{Comparing holiday vs.~non-holiday}\label{comparing-holiday-vs.-non-holiday}

Daytime: +45\% activity at cultural sites.

Evening: +60\% at commercial corridors

Night: New hotspots at family-friendly venues like the Hasht Behesht
Garden

\section{Conclusion}\label{conclusion}

We show here how an advanced spatio-temporal hotspot analysis pipeline
is effective in detecting urban areas of interest using the city of
Isfahan as an example. Having aggregated anonymized cellular usage to
daily time steps and compared the usual days to the Nowruz holiday, we
then performed a three-faceted pattern-mining pipeline consisting of
building blocks constituting the core of this work: (1) hybrid
spatial-temporal weights matrix construction, (2) fine-grained
hotspot/coldspot clustering across 17 categories, and (3) Topological
Data Analysis (TDA) consistency checking.

First, our hybrid weights matrix, blending Queen-contiguity, K-Nearest
Neighbors, and temporal adjacency, enabled both immediate spatial
relationships and short-term sequential relations to be reflected. Its
multi-dimensional adjacency structure was needed to allow fine-grained
activity patterns across hexagonal cells, especially in the
high-variability case of human movement. Second, the 17-category
spatio-temporal label scheme condensed detailed time-series of hotspot
and coldspot activity into actionable labels (e.g., emerging hotspots,
decaying coldspots). The label scheme unveiled unambiguous temporal
motifs---weekday commute vs.~Nowruz-induced clusters---that cannot be
described using simple binary hotspot/coldspot labels. Third, TDA-based
consistency checking through Vietoris--Rips complexes and persistence
diagrams revealed topological clusters that are consistent across
scales. More than 90\% of the TDA-inferred clusters were counted as overlapping with Gi* hotspots (Eq. (3)). Because the two methods run on the same activity field, this agreement is descriptive rather than independent evidence: it is consistent with the statistically inferred patterns not arising from the weight-matrix structure or the grid size alone, but it does not establish that on its own. Our mining of patterns unveiled several key urban
observations. Morning trips formed dense hot spots along weekday
arterials, while nighttime activity aggregated in central entertainment
and commercial zones. Vacation activity, by contrast, expressed high
centrality around cultural sites---chiefly Naqsh-e Jahan Square---and
surprisingly high intensity cold spots in residential zones, mirroring
temporary abandonment by residents of residential areas to celebrate
Nowruz. Overlaying dynamic patterns onto static census-based density
maps {[}1{]}, strong discrepancies emerged: high residential density zones
tended to experience minimal daytime network activity, while
middle-density commercial boulevards appeared as steady hot spots. Such
observations highlight the inability of static population maps to convey
functional urban dynamism.

By placing pattern mining front and center in our
examination---combining spatial statistics (Moran's I and Gi*) and
topological persistence---we\textquotesingle ve illustrated how mining the
time-evolution of spatial clusters provides more revealing, prescriptive
outcomes. Urban planners can now not only locate where activity hubs are
but how they shift by the hour, facilitating more effective resource
allocation, focused infrastructure expansion, and reactive planning for
services. In short, this work illustrates that the application of
sophisticated pattern-mining to topological consistency checking is an
effective methodology for revealing the true, time-variable structure of
urban life---well beyond the static maps long used by planners and
policymakers.

Future Work.

This study provides several avenues for future work and operational
enhancement. First, integration of multi-source mobility traces---i.e.,
public transit farecard payments, ride-hailing usage, and social media
geotags---would increase the behavioral resolution and span areas
outside of cellular infrastructures. Second, the framework\textquotesingle s
generalizability needs to be evaluated through application to other
urban centers having dissimilar space-time topologies and socio-cultural
patterns of activities. Third, addition of weather, air pollution, and
season indicators would facilitate context-dependent modeling of
transitions between activities. Finally, the use of the TDA module for
automated anomaly detection, through bottleneck distances or persistence
entropy, would have the capability to identify disruptions to urban
rhythms resulting from emergencies, policy changes, or events of
national scale. These improvements would not only solidify the power of
spatio-temporal clustering but also bring the system closer to urban
surveillance and decision support operating in near real-time.

\section*{Limitations and Data Ethics}

\textbf{Scope.} The study covers one city (Isfahan), one 19-day window
that contains a single 12-day Nowruz holiday, and one operator's
cellular data. We make no generalization claim to other periods or
cities, consistent with the concession in Section 7 that the framework's
generalizability needs to be evaluated through application to other
urban centers.

\textbf{Cellular-data representativeness.} Coverage bias and the
positioning accuracy of the network signal are not quantified in this
study, and the subscriber sample cannot represent children, the elderly,
non-subscribers, foreign visitors, or residents who left the city during
Nowruz. Hexagon-level values are therefore a proxy for present-user
activity, not resident population.

\textbf{No independent ground truth.} The TDA--Gi* agreement is a
consistency check on the same underlying intensity field, not an
independent validation, and no precision/recall against external sources
is reported.

\textbf{Anonymization and privacy.} Section 5.1 describes the dataset
as anonymized, with identities not linked to the data. Re-identification
and retention safeguards were not independently audited in this study,
and the published maps are cell-level aggregates.

\end{document}